\documentclass[pdflatex,sn-nature]{sn-jnl}%

\usepackage{graphicx}%
\usepackage{multirow}%
\usepackage{amsmath,amssymb,amsfonts}%
\usepackage{amsthm}%
\usepackage[title]{appendix}%
\usepackage{xcolor}%
\usepackage{textcomp}%
\usepackage{manyfoot}%
\usepackage{booktabs}%
\usepackage{listings}%

\theoremstyle{thmstyleone}%

\theoremstyle{thmstyletwo}%

\theoremstyle{thmstylethree}%

\begin{document}

\title[NeuroWave: A Hybrid Foundation Model and Wavelet Framework for EEG-Based Parkinson’s Disease Detection]{NeuroWave: A Hybrid Foundation Model and Wavelet Framework for EEG-Based Parkinson’s Disease Detection}

\author[1]{\fnm{Sarina} \sur{Heshmati}}\email{sarinaheshmati@aut.ac.ir}

\author[1]{\fnm{Yasamin} \sur{Tafakor}}\email{yasi.tafakor@aut.ac.ir}

\author[2]{\fnm{Omid} \sur{Saghatchian}}\email{o.saghatchian@mail.sbu.ac.ir}

\author*[1]{\fnm{Fatemeh} \sur{Shakeri}}\email{f.shakeri@aut.ac.ir}

\affil*[1]{\orgdiv{Computer Science Department}, \orgname{Amirkabir University of Technology}, \orgaddress{\street{Hafez Ave}, \city{Tehran}, \postcode{159163-4311}, \country{Iran}}}

\affil[2]{\orgdiv{Computer and Data Sciences}, \orgname{Shahid Beheshti University}, \orgaddress{\street{Daneshjou Blvd}, \city{Tehran}, \postcode{1983969411}, \country{Iran}}}

\abstract{
Electroencephalography (EEG) offers a non-invasive, low-cost approach to investigating neurophysiological changes associated with Parkinson's disease (PD). We propose NeuroWave, a hybrid framework that combines frozen EEG foundation-model representations with wavelet-based time--frequency features to distinguish diagnosed PD patients from healthy controls (HC) using resting-state EEG. NeuroGPT, CBraMod, and LEAD are evaluated independently as feature extractors without task-specific fine-tuning. In parallel, a four-level discrete wavelet transform using Symlet-4 extracts per-channel energy features. Each feature stream is transformed before fusion and binary classification. We evaluate wavelet-only, foundation-model-only, and hybrid representations on two datasets using both random chunk-based and subject-independent splits. Hybrid LEAD achieves the highest mean subject-disjoint accuracy on the University of New Mexico dataset (80.96\%), while hybrid NeuroGPT achieves the highest on OpenNeuro ds004584 (68.82\%). Chunk-based accuracy is substantially higher, but subject overlap can yield optimistic estimates of performance on unseen individuals. These results suggest that wavelet features can complement pretrained EEG representations, although the benefit varies across models and datasets. Small test cohorts limit conclusions about clinical utility, and the study does not establish early or prodromal PD detection.
}


\maketitle

\section{Introduction}\label{sec:intro}

Parkinson's disease (PD) is a widespread neurodegenerative disorder that affects millions of individuals worldwide~\cite{olagunju2023mitochondrial}. PD is characterized by both motor and non-motor symptoms. Non-motor symptoms include anxiety and depression, while motor symptoms include bradykinesia, rigidity, and resting tremor~\cite{muleiro2024comprehensive}. One of the main pathological characteristics of PD is the loss of dopaminergic neurons in the substantia nigra~\cite{sonne2024neuroanatomy}. Early and accurate diagnosis is important for managing the disease. However, diagnosis still relies primarily on clinical symptoms, particularly motor symptoms, which often become apparent after substantial neurodegeneration has already occurred~\cite{jankovic2005progression,beitz2014parkinson}. Studies have also suggested that neurodegenerative changes may begin many years before the onset of clinical symptoms~\cite{horsager2022clinical}.

Yet, identifying neural alterations associated with PD remains a major challenge, as physiological changes can be difficult to capture through conventional analysis. Electroencephalography (EEG) provides a non-invasive and accessible approach for investigating brain activity and detecting neurophysiological alterations associated with PD. Due to its high temporal resolution, relatively low cost, and wide availability in clinical settings, EEG has become an attractive modality for PD-related research~\cite{niedermeyer2005electroencephalography}. These characteristics also enable repeated measurements with minimal risk, making EEG a promising tool for studying brain dynamics associated with neurological disorders.

Despite these advantages, extracting reliable biomarkers from EEG remains challenging due to its complex, high-dimensional, and noise-prone nature. Consequently, advanced computational approaches are required to uncover meaningful patterns from EEG signals and support accurate PD classification.

Deep learning has transformed EEG analysis by enabling the automatic extraction of spatial and temporal features directly from signals, reducing the need for manual feature engineering~\cite{lotte2018review,schirrmeister2017deep}. More recently, foundation models have introduced another approach to EEG representation learning. These models are pretrained on large datasets to learn representations that can be adapted or transferred to different downstream tasks~\cite{bommasani2021opportunities}. In EEG analysis, models such as NeuroGPT~\cite{Neuro-GPT} use self-supervised learning to extract spatiotemporal patterns from EEG recordings. Rather than training a feature extractor from scratch for each task, pretrained encoders can be used to obtain learned representations, which is particularly relevant when labeled clinical datasets are limited.

However, although pretrained EEG models can capture complex patterns from brain activity, their representations may not explicitly preserve all the frequency-specific information relevant to PD. Changes in EEG rhythms and spectral characteristics have been associated with PD, and traditional signal-processing techniques remain useful for analyzing these patterns. Wavelet transforms, in particular, provide time-frequency representations that capture changes in EEG activity across different temporal scales~\cite{subasi2007eeg}. This raises the question of whether wavelet-based features can provide useful information alongside representations obtained from pretrained EEG models.

In this work, we propose NeuroWave, a hybrid framework that combines learned representations from EEG foundation models with wavelet-based time-frequency features for PD detection. We evaluate three pretrained models, NeuroGPT, CBraMod, and LEAD, each used as a frozen feature extractor without task-specific fine-tuning. These models were selected because they represent different approaches to EEG representation learning. NeuroGPT uses self-supervised reconstruction pretraining, CBraMod explicitly models temporal and inter-channel relationships, and LEAD was developed for EEG-based Alzheimer's disease detection. By considering these different models, we aim to investigate whether the contribution of wavelet features depends on the pretrained representation with which they are combined.

Complementing these embeddings, we apply the Discrete Wavelet Transform (DWT) to extract multi-resolution features from the EEG signals. The wavelet-based features describe the distribution of signal energy across different scales, while the pretrained embeddings provide learned representations of the EEG. Both feature streams are processed independently before being combined for classification. This hybrid representation forms the basis of NeuroWave.

We evaluate the proposed framework on two independent resting-state EEG datasets containing patients with PD and healthy controls (HC). We compare wavelet-only, foundation-model-only, and hybrid representations using both chunk-based and subject-independent data splits. The latter is particularly important because high classification accuracy on EEG chunks does not necessarily indicate that a model can generalize to previously unseen subjects. Our results show that combining wavelet features with pretrained embeddings can improve classification performance in some settings, although the improvement is not consistent across models and datasets. These findings highlight both the potential of combining learned and handcrafted EEG representations and the importance of subject-independent evaluation.

The remainder of this paper is organized as follows. Section~\ref{sec:related_work} reviews related work on EEG foundation models, PD detection, and evaluation strategies. Section~\ref{sec:method} describes the proposed NeuroWave framework, datasets, and experimental setup. Section~\ref{sec:experiments} presents and analyzes the experimental results, including the label-noise experiments and comparisons with prior work. Finally, Section~\ref{sec:conclusion} summarizes the main findings and discusses the limitations and directions for future research.

\section{Related Work}\label{sec:related_work}

\subsection{EEG Foundation Models}

Recent advances in self-supervised learning have led to the development of EEG foundation models that aim to learn generalizable representations across multiple downstream tasks in brain-computer interface (BCI) applications and clinical diagnostics. These models differ in their architectures, pretraining objectives, and approaches to capturing spatial and temporal information from EEG signals.

The Biosignal Transformer (BIOT)~\cite{NEURIPS2023_f6b30f3e} introduced a transformer-based framework for general biosignal representation learning, supporting heterogeneous modalities such as EEG, electrocardiography (ECG), and human activity signals. By addressing challenges including variable sequence lengths, missing channels, and different recording configurations, BIOT enables cross-dataset pretraining and transfer learning.

Large-scale EEG representation learning has been further explored through models such as LaBraM~\cite{jiang2024largebrainmodellearning} and CBraMod~\cite{wang2025cbramodcrisscrossbrainfoundation}. LaBraM learns EEG representations through unsupervised pretraining with a neural tokenizer and vector-quantized neural spectrum prediction, enabling the extraction of temporal and spatial features. CBraMod employs a criss-cross transformer architecture with parallel attention mechanisms to separately model temporal and inter-channel dependencies. Both models have demonstrated promising performance across EEG benchmarks, although they use different strategies for learning representations from multichannel signals.

Other models have explored additional approaches to EEG representation learning. The Graph-Enhanced EEG Foundation Model (GEFM)~\cite{wang2025gefmgraphenhancedeegfoundation} incorporates graph neural networks with masked autoencoders to capture relationships between EEG channels. The Adaptive Large Foundation model for EEG signal representation (ALFEE)~\cite{xiong2025alfeeadaptivelargefoundation} addresses variability in EEG recording configurations through adaptive channel and temporal encoders combined with multiple pretraining objectives.

NeuroGPT~\cite{Neuro-GPT} introduced a foundation model for EEG-based BCI applications by combining an EEG encoder with a GPT-based architecture. Through self-supervised reconstruction pretraining, NeuroGPT learns spatiotemporal EEG representations and demonstrates promising performance after fine-tuning on motor imagery tasks. In our work, we use its pretrained EEG encoder to extract representations without task-specific fine-tuning.

The LEAD model~\cite{wang2025leadlargefoundationmodel} takes a more clinically oriented approach by focusing on EEG-based Alzheimer's disease (AD) detection. It integrates a subject-regularized spatiotemporal transformer and AD-guided contrastive pretraining to improve subject-level classification. Unlike general-purpose EEG foundation models, LEAD incorporates information related to a particular neurological disorder during pretraining. This makes it relevant to our investigation of whether representations developed for AD can also be useful for PD detection.

More recently, EEG foundation models have been developed to address limitations related to recording variability and the representation of EEG patterns at different scales. REVE~\cite{ouahidi2025reve} uses positional encoding to accommodate different electrode arrangements and recording lengths, with large-scale pretraining intended to support transfer across EEG tasks. Its reported performance under linear probing makes it particularly relevant to studies that use frozen pretrained representations. CSBrain~\cite{zhou2025csbrain}, on the other hand, focuses on capturing EEG information at different spatial and temporal scales through cross-scale tokenization and structured attention. These developments highlight the importance of both recording flexibility and multi-scale information in EEG representation learning.

Among the available foundation models, we selected NeuroGPT, CBraMod, and LEAD to investigate how different pretrained representations perform when combined with wavelet-based features. NeuroGPT provides representations learned through self-supervised reconstruction, CBraMod explicitly models temporal and inter-channel relationships, and LEAD provides a different perspective through pretraining directed toward another neurodegenerative disorder. Our selection is therefore intended to compare different representation-learning approaches rather than to provide an exhaustive benchmark of EEG foundation models. Other models, particularly REVE and CSBrain, are also relevant to this problem, but are not evaluated in the present study. We do not claim that the three selected models outperform these alternatives.

\subsection{PD Detection via Deep Learning}

Deep learning approaches have increasingly been adopted for Parkinson's disease detection from EEG signals due to their ability to learn features from complex neural activity patterns. Previous studies have investigated different combinations of signal-processing methods, handcrafted features, and machine learning or deep learning classifiers.

A study by Wu et al.~\cite{s24144634} proposed an EEG-based PD classifier using channel selection and multi-scale time-frequency feature extraction. The authors extracted features using Butterworth filtering and wavelet packet transforms and identified informative EEG channels to reduce dimensionality. Another DWT-based approach~\cite{aljalal2022detection} decomposed EEG signals into multiple frequency sub-bands and extracted entropy-based features from the reconstructed wavelet components. These features were then classified using conventional machine learning models, including support vector machines (SVM), random forests (RF), and k-nearest neighbors (KNN). Such approaches demonstrate the usefulness of spectral and time-frequency features for distinguishing PD patients from healthy controls.

Hybrid deep learning frameworks have also been explored. Jibon et al.~\cite{jibon2024parkinsons} combined power spectral density (PSD) features with an autoencoder and a radial basis function neural network to learn latent EEG patterns for PD classification. An AlexNet-based framework using time-frequency representations and wavelet scattering transforms was proposed by Siuly et al.~\cite{SIULY2024108462}. These methods demonstrate different ways of combining signal-processing techniques with neural networks, particularly for capturing frequency-related characteristics of EEG signals.

Other approaches have focused on reducing model complexity or learning directly from EEG recordings. For example, Anjum~\cite{anjum2024parkinsonsdiseaseclassificationeeg} investigated a lightweight CNN architecture with a single convolutional layer for PD classification. Although these approaches differ in their feature extraction and classification strategies, they are generally developed for the specific PD classification task rather than using a pretrained EEG foundation model as a fixed feature extractor.

An important limitation when comparing these studies is that they often use different datasets, preprocessing methods, and evaluation protocols. In particular, classification performance measured on randomly selected EEG segments may differ substantially from performance on previously unseen subjects. This distinction is especially important for EEG recordings, where many highly correlated segments can originate from a single participant. As a result, high segment-level accuracy does not necessarily indicate reliable subject-level classification.

Our work builds on these studies by combining two approaches to feature extraction. Rather than relying exclusively on handcrafted spectral features or representations learned specifically for PD classification, NeuroWave combines wavelet-based features with embeddings obtained from pretrained EEG foundation models. We also evaluate each representation independently to investigate whether their combination provides an advantage over either feature source alone.

\subsection{Evaluation and Generalization in Clinical EEG Classification}

Although deep learning models have achieved promising results on EEG classification tasks, generalization across subjects and recording conditions remains a major challenge. This is particularly important in clinical applications, where a model must ultimately make predictions for individuals who were not included in its training data.

Brookshire et al.~\cite{brookshire2024data} examined data leakage in deep learning studies of translational EEG and highlighted the risks associated with splitting recordings into training and testing sets at the segment level. When segments from the same subject appear in both sets, a classifier may benefit from subject-specific characteristics rather than learning patterns that generalize across individuals. This concern has also been investigated in EEG-based PD classification. TransformEEG~\cite{del2025transformeeg} focused on improving model generalizability under subject-independent evaluation. Related work by Del Pup et al.~\cite{delpup2025partitioning} examined the effects of different data-partitioning strategies and showed that the evaluation protocol can substantially influence reported classification performance.

Recent studies have also considered the generalization of EEG foundation models to clinical tasks. EEG-Bench~\cite{kastrati2025eegbench} evaluated foundation models across multiple clinical EEG applications, including PD detection, and found that pretrained models do not consistently outperform simpler baselines. EEG-FM-Compass~\cite{liu2026eegfmcompass} similarly compared EEG foundation models with specialist models under different evaluation settings, highlighting limitations in the transferability of pretrained representations. Zare~\cite{zare2026stresstesting} further examined frozen EEG representations for clinical decoding and emphasized the importance of subject-independent evaluation, appropriate baselines, and dataset characteristics. These studies suggest that the effectiveness of pretrained EEG representations cannot be assumed solely from their performance on general EEG benchmarks.

Generalization across datasets presents an additional challenge. Avola et al.~\cite{avola2025benchmarking} compared machine learning and deep learning approaches for PD classification under a common evaluation setting. Other studies have examined transfer between EEG datasets more directly. GEPD~\cite{zhang2025gepd} investigated the use of generative adversarial augmentation to improve generalization, while Rasmussen et al.~\cite{rasmussen2026robust} evaluated PD classification across independent cohorts and examined how differences between populations affect performance. Such studies highlight the importance of evaluating models beyond the specific subjects and recording conditions used during training.

Taken together, the literature shows that both signal-processing techniques and learned EEG representations can provide useful information for PD classification, but their effectiveness depends on the data and evaluation protocol. Recent foundation-model benchmarks also indicate that pretrained representations do not necessarily outperform conventional features in clinical settings. This motivates investigating whether wavelet-based features provide additional information when combined with frozen EEG foundation-model embeddings.

In this work, we evaluate this combination using NeuroGPT, CBraMod, and LEAD on two resting-state PD EEG datasets. We compare the individual feature sources with their hybrid representations and use subject-independent evaluation to assess classification on unseen individuals. Although we consider multiple datasets, each dataset is used for separate training and testing, and we do not perform cross-dataset transfer. Our goal is to investigate the usefulness and limitations of combining pretrained EEG representations with wavelet-based features for PD detection.

\section{Methodology}\label{sec:method}

\begin{figure*}[htbp]
    \centering
    \includegraphics[width=\textwidth]{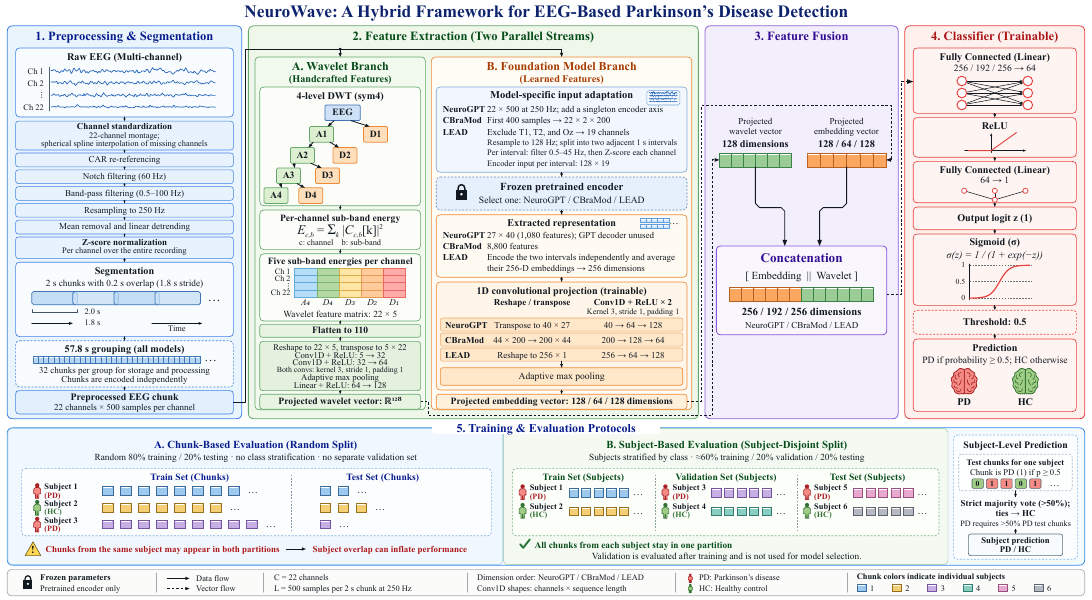}
    \caption{Overview of the NeuroWave pipeline for EEG-based detection of Parkinson's disease. The figure was produced using Python with AI-assisted visualization code, reviewed and verified by the authors.} 
    
    \label{fig:architecture}
\end{figure*}

This section presents the proposed NeuroWave framework, a hybrid EEG representation learning pipeline that combines pretrained EEG foundation model embeddings with wavelet-based time--frequency features for PD detection. Figure~\ref{fig:architecture} provides an overview of the framework, including EEG preprocessing and segmentation, dual-stream feature extraction, feature fusion, classification, and the two evaluation protocols.

\subsection{EEG Preprocessing and Segmentation}\label{sec:preprocessing}

First, the channel montage was standardized using the international 10--20 electrode placement system. A consistent set of 22 EEG channels was used across all datasets: Fp1, Fp2, F7, F3, Fz, F4, F8, T1, T3, C3, Cz, C4, T4, T2, T5, P3, Pz, P4, T6, O1, Oz, and O2. If any expected channel was missing from a recording, its signal was reconstructed using spherical spline interpolation, thereby maintaining a complete and consistent set of channels. This step is particularly important for foundation models that assume fixed or partially fixed spatial configurations of electrodes. All signals were then re-referenced to the common average reference (CAR), which centers each channel's voltage relative to the mean and mitigates bias from any single reference electrode.

To suppress mains interference, a 60~Hz notch filter was applied to remove power-line noise. The data were subsequently band-pass filtered from 0.5~Hz to 100~Hz, attenuating slow drifts and high-frequency noise while preserving the canonical EEG frequency bands relevant for PD analysis. After filtering, recordings were resampled to a unified sampling rate of 250~Hz, ensuring consistency across datasets. Any DC offset was removed by subtracting the per-channel mean, and a linear detrend was applied to eliminate residual low-frequency trends. Finally, all channels were normalized using Z-score normalization (zero mean, unit variance) on a per-channel basis over the entire recording, standardizing signal amplitudes while preserving relative temporal dynamics.

Following preprocessing, the continuous EEG recordings were segmented into fixed-length temporal units. Each subject’s recording was first divided into consecutive, non-overlapping segments of 57.8~seconds. Within each 57.8~s segment, the signal was further subdivided into shorter overlapping chunks of 2.0~seconds, with an overlap of 0.2~seconds between successive chunks (i.e., chunk onsets spaced 1.8~s apart), yielding exactly 32 chunks per segment. Only complete segments containing all 32 chunks were retained for downstream analysis.

The 57.8-second grouping organizes chunks for storage and
processing. In the NeuroGPT encoder extraction used here,
the segment and chunk dimensions are merged, and each
2.0-second chunk is encoded independently without
cross-chunk attention or higher-level temporal aggregation. CBraMod processes each 2.0-second chunk independently. For LEAD, each chunk is represented by the average of embeddings from its two consecutive 1.0-second intervals. Neither model uses the higher-level 57.8-second grouping for temporal aggregation. Adopting a unified chunk definition across all models ensures consistency in temporal resolution, while allowing each foundation model to process the inputs according to its architectural design. 

All foundation models are employed as frozen feature extractors without task-specific fine-tuning. They share the preprocessing pipeline described above, with model-specific input adaptations, including additional preprocessing for LEAD and sample selection for CBraMod, as described in Section~\ref{sec:method_feature_extraction}.

\subsection{Feature Extraction}\label{sec:method_feature_extraction}

To capture both interpretable spectral characteristics and learned spatiotemporal patterns, we adopt a dual-stream feature extraction strategy. The first stream computes handcrafted features using wavelet decomposition, while the second stream extracts learned representations using pretrained EEG foundation models. Both streams operate on the same segmented EEG input and produce complementary information that is fused at the classification stage.

\subsubsection*{Wavelet-Based Features:}

Since EEG signals are non-stationary and contain transient oscillatory patterns across multiple temporal scales, we employ the DWT to obtain a multi-resolution representation. Given a discrete EEG signal $x[n]$, where $A_0[n]=x[n]$, the approximation and detail coefficients at decomposition level $j$ are recursively computed as:

\begin{equation}
	A_j[k]=\sum_n A_{j-1}[n]h[2k-n],
	\qquad
	D_j[k]=\sum_n A_{j-1}[n]g[2k-n],
\end{equation}

where $h[n]$ and $g[n]$ denote the low-pass scaling filter and high-pass wavelet filter, respectively. The approximation coefficients represent low-frequency components, whereas detail coefficients capture higher-frequency information at different scales.

For each sub-band, the wavelet energy is calculated as:
\begin{equation}
E_{c,b} = \sum_k |C_{c,b}[k]|^2,
\end{equation}
where $C_{c,b}$ denotes the wavelet coefficients of channel $c$ in sub-band $b \in \{A_4,D_4,D_3,D_2,D_1\}$.

 These energy features provide a compact representation of the spectral energy distribution across multiple temporal scales. In PD, EEG alterations are often associated with frequency-specific changes, such as spectral slowing and abnormalities in alpha and beta rhythms. The DWT provides multi-resolution features for examining
these frequency-specific EEG variations.

We apply the DWT independently to each EEG channel using the Symlet-4 (sym4) mother wavelet, which combines near symmetry, compact support, and four vanishing moments~\cite{daubechies1992ten}. These properties make it suitable for capturing localized variations in short EEG chunks across multiple scales. Each channel is decomposed into four levels using symmetric boundary extension, yielding one approximation coefficient set and four detail coefficient sets. For each coefficient set, the corresponding wavelet energy is computed and used as a feature. The resulting energy values, ordered as $[A_4,D_4,D_3,D_2,D_1]$ for each channel, are concatenated across all 22 channels to form a 110-dimensional handcrafted feature vector, providing an explicit representation of the spectral energy distribution that complements the learned representations extracted by the foundation models.

\subsubsection*{Learned Features from Foundation Models}
We evaluate NeuroGPT, CBraMod, and LEAD independently as
frozen feature extractors. Each model provides a learned
representation that is evaluated both independently and in
combination with the wavelet features. The pretrained
representations are kept fixed during downstream classifier
training. Model-specific extraction procedures are described below.

\paragraph{NeuroGPT.}
For NeuroGPT~\cite{Neuro-GPT}, we extract features from the
EEG Conformer encoder of the loaded model rather than from
its GPT decoder. The preprocessed input is organized as a tensor
of shape $(B,32,22,500)$, where $B$ denotes the number of
57.8-second segments, each containing 32 EEG chunks with
22 channels and 500 samples per channel at 250~Hz.
For feature extraction, the segment and chunk dimensions are merged, and a singleton dimension is added, producing an encoder input of shape $(32B,1,22,500)$. Each chunk is therefore encoded independently:
the 32-chunk grouping does not introduce attention or sequence
modeling across chunks during feature extraction.
The encoder applies convolutional patch embedding followed
by transformer encoding, producing a representation of shape
$(27,40)$ per chunk. This token sequence, equivalent to
1,080 scalar features, is retained for downstream processing
rather than averaged into a single token.
The GPT decoder and the original prediction layers are not
used for feature extraction. The loaded model is placed in
evaluation mode, its parameters are frozen, and extraction
is performed without gradient computation.

\paragraph{CBraMod.}
For CBraMod~\cite{wang2025cbramodcrisscrossbrainfoundation},
each EEG chunk is processed independently after merging the
segment and chunk dimensions. The implementation constructs
two consecutive patches of 200 samples per channel from each
500-sample chunk, yielding an input of shape $(N,22,2,200)$,
where $N$ is the number of chunks in the extraction batch.
Consequently, the first 400 samples, corresponding to 1.6~s
at 250~Hz, are used, while the remaining 100 samples are
not supplied to the encoder.
After loading the model weights, the output projection is
replaced with an identity mapping to expose the encoder
representations. The resulting features have shape
$(N,22,2,200)$ and are flattened across channels, patches,
and embedding dimensions to obtain an 8,800-dimensional
feature vector per chunk. No averaging across chunks is
performed during extraction.
The model is placed in evaluation mode with all parameters
frozen, and features are extracted without gradient computation.

\paragraph{LEAD.}
LEAD~\cite{wang2025leadlargefoundationmodel} is evaluated as a frozen feature extractor to investigate whether representations developed for AD detection are useful for PD classification. For each EEG chunk, 19 of the 22 channels are retained by excluding T1, T2, and Oz, and the signal is resampled to 128~Hz. The chunk is divided into two consecutive 1.0-second intervals, each of which undergoes 0.5--45~Hz frequency-domain filtering and per-channel Z-score normalization. Each interval is supplied to the encoder as a $128 \times 19$ input. Features are extracted from the 12-layer encoder ($d_{\mathrm{model}}=128$), using one aggregated token from the temporal branch and one from the channel branch after GELU activation. For each 2.0-second EEG chunk, two consecutive 1.0-second intervals are encoded separately, and their 256-dimensional embeddings are averaged to obtain a single chunk-level representation. The pretrained model is not fine-tuned on the PD classification task.

\begin{table}[ht]
\centering
\caption{Feature extraction from the pretrained EEG models.
Shapes exclude the batch dimension.}
\label{tab:foundation_extraction}
\small
\begin{tabular}{p{2.1cm}p{3.0cm}p{3.5cm}p{3.0cm}}
\toprule
\textbf{Model}
& \textbf{Input per chunk}
& \textbf{Extracted representation}
& \textbf{Feature size} \\
\midrule

NeuroGPT
& $22 \times 500$; 250~Hz
& EEG Conformer encoder output;
no GPT decoding
& 27 tokens, each with 40 features;
1,080 scalar features \\

\addlinespace

CBraMod
& $22 \times 2 \times 200$;
first 400 samples
& Encoder output before output projection;
flattened without pooling
& 8,800 features \\

\addlinespace

LEAD
& Two 1-second inputs, each $128 \times 19$ at 128~Hz;
0.5--45~Hz band-pass, per-channel $z$-score
& Output of the 12-layer encoder ($d_{\text{model}} = 128$),
one aggregated token from the temporal branch (patch length 4)
and one from the channel branch, after Gaussian Error Linear Unit (GELU);
projection head discarded
& 2 tokens, each with 128 features;
256 scalar features \\

\bottomrule
\end{tabular}
\end{table}

\subsubsection*{Feature Fusion}
For each EEG chunk, the foundation-model representation
and the corresponding wavelet feature vector are supplied
to separate trainable processing branches. The learned
representation is processed by a convolutional module,
while the wavelet features are processed by convolutional layers, adaptive max pooling, and a linear projection followed by a non-linear activation. The resulting representations
are concatenated and passed to the binary classifier.
The downstream architecture is described in Section ~\ref{sec:classification}.

\subsection{Classification Model Architecture}\label{sec:classification}

The classification stage operates on either wavelet features, foundation-model embeddings, or their fused representation. In the hybrid setting, each feature stream is first transformed into a compact latent representation before feature fusion and classification.

For the learned feature stream, the embeddings extracted from the frozen EEG foundation model are processed by a lightweight one-dimensional convolutional module. The NeuroGPT representation is transposed to a shape of $40 \times 27$, while the CBraMod representation is reshaped to $44 \times 200$ and then transposed to $200 \times 44$. The LEAD representation is reshaped to $256 \times 1$. Each module consists of two one-dimensional convolutional layers, with channel dimensions of $40 \rightarrow 64 \rightarrow 128$ for NeuroGPT, $200 \rightarrow 128 \rightarrow 64$ for CBraMod, and $256 \rightarrow 64 \rightarrow 128$ for LEAD. All convolutional layers use a kernel size of 3, stride 1, and padding 1, followed by a ReLU activation. The resulting feature maps are aggregated through adaptive max pooling to obtain fixed-length feature vectors of 128, 64, and 128 dimensions, respectively.

The handcrafted wavelet features are processed independently by reshaping the 110-dimensional feature vector to $22 \times 5$, transposing it to $5 \times 22$, and applying two one-dimensional convolutional layers with 32 and 64 output channels, respectively. These layers use the same kernel size, stride, padding, and activation as the learned feature stream. Adaptive max pooling is followed by a linear projection to a 128-dimensional representation and a ReLU activation.

The outputs of the two streams are then concatenated to form a unified representation of 256 dimensions for NeuroGPT and LEAD and 192 dimensions for CBraMod. This fused feature vector is passed to a fully connected classifier consisting of a 64-dimensional hidden layer with Rectified Linear Unit (ReLU) activation and a final output layer for binary classification. In the wavelet-only and foundation-model-only configurations, the corresponding branch output is supplied directly to the same classifier. The network is trained using binary cross-entropy loss with logits, while inference is performed by applying a sigmoid activation to the output score.

This architecture enables the model to integrate complementary information from both feature sources. The foundation-model embeddings capture high-level spatiotemporal dependencies learned from large-scale EEG corpora, whereas the wavelet features explicitly encode frequency-specific characteristics associated with PD. By combining these representations, the classifier can leverage both data-driven and physiologically interpretable information for PD detection.

\subsection{Data Splitting Strategies}

To evaluate the generalization ability of the proposed framework, two complementary data splitting strategies are used. These strategies are applied consistently across all datasets employed in this study in order to provide comparable measures of performance.

\subsubsection*{Chunk-based split:}
In this protocol, all EEG chunks are pooled and randomly divided into training (80\%) and testing (20\%) sets without class stratification. No separate validation set is used.

\subsubsection*{Patient-based split:}
To obtain a stricter and clinically relevant evaluation, a subject-wise protocol is also used. Under this strategy, all chunks from a given subject are kept together. Subjects are stratified by class and divided into training, validation, and testing sets using an approximate 60/20/20 ratio. Within each class, the numbers of training and validation subjects are rounded down, with the remaining subjects assigned to the test set. This prevents subject overlap between partitions and evaluates generalization to subjects held out from downstream training. The number of training samples is smaller under this protocol, and the model must contend with the natural variability that exists across individuals.

\subsection{Datasets}
{
To evaluate the proposed NeuroWave framework under diverse recording conditions and subject populations, we report experiments on two independent EEG datasets containing PD patients and HC. The selected datasets vary in cohort size, demographic characteristics, acquisition protocols, and recording environments. Models are trained and evaluated separately within each dataset; this assesses performance across datasets. A detailed description of each dataset is provided below.}

\subsubsection*{UNM PD Rest EEG (V2)}
The first dataset used in our study is the UNM PD EEG dataset~\cite{cavanagh2018diminished,cavanagh2017predct}, which includes resting-state EEG recordings from individuals with PD and age-matched HC. The dataset contains 28 individuals with PD and 28 matched HC. The mean age of the PD group is 69.75 $\pm$ 8.59 years, while the control group has a mean age of 69.21 $\pm$ 9.24 years. The PD cohort includes 10 males and 18 females, and the control cohort includes 10 males and 18 females. Recordings were collected using a 64-channel BrainVision system at 500~Hz as part of a broader study investigating neural markers of PD. Although the original experiment included an auditory oddball task, we exclusively utilize the continuous resting-state recordings, including eyes-open and eyes-closed conditions and both ON- and OFF-medication sessions for PD participants. 

\subsubsection*{OpenNeuro ds004584 (Rest Eyes Open)}
The second dataset is the OpenNeuro ds004584 collection~\cite{openneuro_ds004584}, which contains resting-state EEG recordings acquired from older adults as part of a cognitive assessment study. The dataset includes 149 subjects, comprising 100 individuals with PD and 49 HC. The PD group has a mean age of 68.53 $\pm$ 8.06 years, while the control group has a mean age of 70.91 $\pm$ 7.62 years. The PD cohort includes 68 males and 32 females, and the control cohort includes 26 males and 23 females. EEG was recorded using a 64-channel system while participants sat quietly with eyes open, with PD participants on their usual dopaminergic medication. The dataset includes a broad set of neuropsychological evaluations such as Montreal Cognitive Assessment (MoCA) scores, memory assessments, and clinical diagnostic labels. Although the original study focused on predicting cognitive performance, we repurpose the available diagnostic labels for PD classification. In our pipeline, only the continuous resting-state EEG is used, ensuring methodological consistency across all datasets.

\subsubsection*{Ethics and consent.}
This study is a secondary analysis of publicly available, de-identified EEG recordings and did not involve new participant recruitment or EEG acquisition. The original UNM study was approved by the University of New Mexico Office of the Institutional Review Board, and participants provided written informed consent~\cite{cavanagh2018diminished}. The original study associated with OpenNeuro ds004584 was approved by the University of Iowa Institutional Review Board (protocol 201707828), and written informed consent was obtained from participants~\cite{Anjum2024RestingEEG}. The present work used only the previously collected, publicly released data.

\subsection{Experimental Setup}

We evaluate the proposed framework using two independent resting-state EEG datasets, which differ in acquisition hardware, demographic composition, and recording conditions. All datasets are processed using the same preprocessing and segmentation pipeline described in Section~\ref{sec:preprocessing}.

\subsubsection*{Feature representations:}
We consider three types of input representations: (1) handcrafted wavelet features, (2) learned embeddings obtained from pretrained EEG foundation models (NeuroGPT, CBraMod, and LEAD), and (3) a hybrid representation formed by concatenating both feature types. Each foundation model is evaluated independently in a frozen feature extraction setting without fine-tuning.

\subsubsection*{Model variants:}
For each dataset, three families of models are trained: wavelet-only models, foundation model-only models, and hybrid models combining both representations. This design enables direct comparison between handcrafted features, learned embeddings, and their fusion. The pretrained EEG embeddings and wavelet features are cached and reused across classifier training runs, so the frozen encoders do not need to be rerun for every configuration or seed.

\subsubsection*{Classifier and training:}
All models use the classifier architecture described in Section~\ref{sec:classification}. The classifier is trained using the Adam optimizer with a learning rate of $10^{-3}$ and the \texttt{BCEWithLogitsLoss} objective. The model outputs a single logit, and a sigmoid function is applied during inference for binary classification. No dropout, batch normalization, or weight decay is used.

Training is performed using a batch size of 64 for 100 fixed epochs without class weighting or learning rate scheduling. No early stopping is applied, and the final model weights are used for evaluation. Results are reported as mean $\pm$ sample standard deviation over seeds 41, 42, and 43.

For the chunk-based protocol, we use separate training and test partitions. For the subject-disjoint protocol, training, validation, and test subjects are kept separate. Validation performance is evaluated after training and is not used for model selection. Within each dataset, evaluation protocol, and seed, identical data partitions are used across all model configurations and label-corruption conditions.

\subsubsection*{Evaluation protocols:}
To assess generalization, two splitting strategies are employed. In the chunk-based split, all segments are pooled and randomly divided into training and testing sets. Since segments from the same subject may appear in both sets, this protocol permits subject overlap and may therefore yield optimistic performance estimates. In the patient-based split, all chunks from a given subject are assigned exclusively to the training, validation, or testing set, thereby preventing subject overlap and providing a stricter assessment of cross-subject generalization.

\subsubsection*{Metrics:}
We report accuracy, precision, recall, and F1 score at both the chunk and subject levels.  For subject-level evaluation, each chunk is classified as PD when its predicted probability is at least 0.5. A subject is classified as PD only when more than half of its test chunks are predicted as PD; ties are assigned to HC. PD is treated as the positive class for precision, recall, and F1 score, with undefined metrics assigned a value of zero.

\section{Results}\label{sec:experiments}

\subsection{Results and Analysis}

\begin{table*}[t]
\centering
\caption{Results on UNM PD Rest EEG (V2), 56 subjects. Values are mean $\pm$ sample standard deviation over seeds 41, 42, and 43. Chunk-based scores are measured on test chunks from random chunk splits; subject-level scores use held-out subjects under subject-disjoint splits. Bold indicates the highest mean and underlining the second-highest distinct mean in each column.}
\label{tab:unm_results}
\resizebox{\textwidth}{!}{%
\begin{tabular}{l|cccc|cccc}
\toprule
\textbf{Feature Set / Model} & \multicolumn{4}{c|}{\textbf{Chunk-based (test chunks)}} & \multicolumn{4}{c}{\textbf{Subject-disjoint (test subjects)}} \\
\cmidrule(lr){2-5} \cmidrule(lr){6-9}
 & Acc (\%) & Prec (\%) & Rec (\%) & F1 (\%) & Acc (\%) & Prec (\%) & Rec (\%) & F1 (\%) \\
\midrule
Wavelet only (sym4)
& $97.31 \pm 0.36$ & $98.11 \pm 0.43$ & $97.87 \pm 0.11$ & $97.99 \pm 0.27$
& $76.20 \pm 10.92$ & $\underline{74.54 \pm 10.79}$ & $80.96 \pm 16.50$ & $77.03 \pm 10.42$ \\

NeuroGPT only
& $96.43 \pm 0.36$ & $97.26 \pm 0.21$ & $97.40 \pm 0.44$ & $97.33 \pm 0.27$
& $73.81 \pm 17.98$ & $69.91 \pm 16.22$ & $85.71 \pm 14.29$ & $76.95 \pm 15.51$ \\

CBraMod only
& $97.64 \pm 0.24$ & $98.14 \pm 0.25$ & $98.34 \pm 0.13$ & $98.24 \pm 0.18$
& $76.19 \pm 17.98$ & $72.35 \pm 16.64$ & $\underline{90.48 \pm 8.25}$ & $80.00 \pm 13.33$ \\

LEAD only
& $\mathbf{99.63 \pm 0.12}$ & $\mathbf{99.72 \pm 0.22}$ & $\mathbf{99.72 \pm 0.05}$ & $\mathbf{99.72 \pm 0.09}$
& $73.81 \pm 8.25$ & $72.22 \pm 12.73$ & $85.71 \pm 14.29$ & $76.87 \pm 3.16$ \\

Hybrid NeuroGPT + sym4
& $98.30 \pm 0.10$ & $98.65 \pm 0.15$ & $98.82 \pm 0.26$ & $98.73 \pm 0.08$
& $73.81 \pm 25.08$ & $72.22 \pm 25.46$ & $80.95 \pm 21.82$ & $76.11 \pm 23.35$ \\

Hybrid CBraMod + sym4
& $97.18 \pm 0.61$ & $97.91 \pm 0.28$ & $97.88 \pm 0.87$ & $97.90 \pm 0.47$
& $\underline{78.57 \pm 12.37}$ & $\mathbf{78.35 \pm 19.15}$ & $85.71 \pm 14.29$ & $\underline{80.50 \pm 10.70}$ \\

Hybrid LEAD + sym4
& $\underline{99.27 \pm 0.16}$ & $\underline{99.44 \pm 0.13}$ & $\underline{99.47 \pm 0.22}$ & $\underline{99.45 \pm 0.12}$
& $\mathbf{80.96 \pm 4.13}$ & $74.26 \pm 3.95$ & $\mathbf{95.24 \pm 8.25}$ & $\mathbf{83.29 \pm 3.84}$ \\
\bottomrule
\end{tabular}%
}
\end{table*}

\begin{table*}[t]
\centering
\caption{Results on OpenNeuro ds004584 (resting-state, eyes open), 149 subjects. Values are mean $\pm$ sample standard deviation over seeds 41, 42, and 43. Chunk-based scores are measured on test chunks from random chunk splits; subject-level scores use held-out subjects under subject-disjoint splits. Bold indicates the highest mean and underlining the second-highest distinct mean in each column.}
\label{tab:iowa_results}
\resizebox{\textwidth}{!}{%
\begin{tabular}{l|cccc|cccc}
\toprule
\textbf{Feature Set / Model} & \multicolumn{4}{c|}{\textbf{Chunk-based (test chunks)}} & \multicolumn{4}{c}{\textbf{Subject-disjoint (test subjects)}} \\
\cmidrule(lr){2-5} \cmidrule(lr){6-9}
 & Acc (\%) & Prec (\%) & Rec (\%) & F1 (\%) & Acc (\%) & Prec (\%) & Rec (\%) & F1 (\%) \\
\midrule
Wavelet only (sym4)
& $91.65 \pm 0.80$ & $94.36 \pm 1.63$ & $92.87 \pm 3.14$ & $93.57 \pm 0.80$
& $62.37 \pm 3.73$ & $67.17 \pm 4.74$ & $\mathbf{83.34 \pm 7.64}$ & $74.07 \pm 1.30$ \\

NeuroGPT only
& $88.08 \pm 0.23$ & $90.58 \pm 0.83$ & $91.34 \pm 1.28$ & $90.95 \pm 0.22$
& $62.37 \pm 8.12$ & $68.95 \pm 2.75$ & $75.00 \pm 15.00$ & $71.53 \pm 8.42$ \\

CBraMod only
& $89.74 \pm 0.90$ & $91.26 \pm 0.90$ & $93.28 \pm 0.59$ & $92.25 \pm 0.73$
& $62.37 \pm 11.33$ & $75.81 \pm 21.42$ & $71.67 \pm 10.41$ & $71.50 \pm 3.46$ \\

LEAD only
& $\mathbf{99.22 \pm 0.08}$ & $\mathbf{99.58 \pm 0.08}$ & $\mathbf{99.23 \pm 0.05}$ & $\mathbf{99.41 \pm 0.07}$
& $\underline{67.74 \pm 6.45}$ & $\underline{77.29 \pm 13.55}$ & $75.00 \pm 10.00$ & $75.06 \pm 3.17$ \\

Hybrid NeuroGPT + sym4
& $94.55 \pm 0.37$ & $95.36 \pm 0.45$ & $96.37 \pm 0.42$ & $95.87 \pm 0.31$
& $\mathbf{68.82 \pm 1.87}$ & $73.46 \pm 2.68$ & $\underline{81.67 \pm 11.55}$ & $\mathbf{76.96 \pm 3.38}$ \\

Hybrid CBraMod + sym4
& $90.23 \pm 1.64$ & $92.21 \pm 0.76$ & $92.95 \pm 1.82$ & $92.57 \pm 1.28$
& $66.67 \pm 1.87$ & $71.74 \pm 5.31$ & $\underline{81.67 \pm 12.59}$ & $\underline{75.76 \pm 2.98}$ \\

Hybrid LEAD + sym4
& $\underline{98.05 \pm 0.32}$ & $\underline{98.63 \pm 0.05}$ & $\underline{98.39 \pm 0.44}$ & $\underline{98.51 \pm 0.25}$
& $65.59 \pm 3.72$ & $\mathbf{83.33 \pm 17.98}$ & $66.67 \pm 20.82$ & $70.75 \pm 4.17$ \\
\bottomrule
\end{tabular}%
}
\end{table*}

Tables~\ref{tab:unm_results} and~\ref{tab:iowa_results} report the performance of wavelet-only models, foundation-model-only baselines, and their hybrid combinations across two independent resting-state EEG datasets. Results are presented as mean $\pm$ sample standard deviation over seeds 41, 42, and 43. Chunk-based scores come from random chunk splits, while subject-level scores come from subject-disjoint test sets.

\subsubsection*{Chunk-level performance.}
At the chunk level, the wavelet-only, NeuroGPT-only, and CBraMod-only models achieve high classification performance on both datasets. This reflects the relative ease of discriminating short EEG segments when training and testing samples may originate from the same subject. Wavelet-only models are particularly strong, with mean chunk-level accuracy of 97.31\% on UNM and 91.65\% on ds004584.

Among the foundation-model-only baselines, NeuroGPT and CBraMod perform competitively, although their relative ranking varies by dataset. LEAD achieves the highest mean chunk-level accuracy on both datasets: 99.63\% on UNM and 99.22\% on ds004584.

Combining NeuroGPT with wavelet features improves its mean chunk-level accuracy on both datasets. On ds004584, for example, accuracy increases from 88.08\% to 94.55\%. In contrast, adding wavelet features to LEAD slightly reduces its chunk-level accuracy on each dataset. These results indicate that fusion can be helpful, but its benefit depends on the pretrained representation. Chunk-level results should be interpreted cautiously because highly correlated, and sometimes overlapping, chunks from the same subjects can appear in both training and testing.

\subsubsection*{Subject-level performance and generalization.}
A more stringent evaluation is provided by the subject-level results, where performance is markedly lower and more heterogeneous than at the chunk level, and clear differences emerge between feature representations and across datasets.

Subject-level metrics are obtained by majority voting over chunk predictions and evaluating on subjects held out from training. Each test split contains 14 subjects on UNM and 31 on ds004584. Because these test cohorts are small, individual misclassified subjects can shift the reported metrics noticeably.

The class distributions of the held-out subjects yield majority-class accuracy baselines of 50.00\% and 64.52\% for UNM and ds004584, respectively. The highest mean subject-level accuracies exceed these baselines on both datasets, although the improvement is more modest on ds004584. Given the small test cohorts and variability across seeds, these differences should be interpreted alongside precision, recall, and F1 scores rather than accuracy alone.

On the UNM dataset (Table~\ref{tab:unm_results}), hybrid LEAD with wavelet achieves the highest mean subject-level accuracy (80.96\%), followed by hybrid CBraMod with wavelet (78.57\%). Adding wavelet features improves the accuracy of both LEAD and CBraMod, whereas hybrid NeuroGPT matches the accuracy of NeuroGPT alone (73.81\%). Wavelet-only reaches 76.20\%. These results show that combining the two feature types can improve subject-level performance, although the benefit depends on the foundation model.

On OpenNeuro ds004584 (Rest Eyes Open; Table~\ref{tab:iowa_results}), hybrid NeuroGPT with wavelet achieves the highest mean subject-level accuracy (68.82\%) and F1 score (76.96\%). Hybrid NeuroGPT improves on NeuroGPT alone (62.37\% accuracy), while hybrid CBraMod also improves on CBraMod-only accuracy (66.67\% versus 62.37\%) and hybrid LEAD performs below LEAD alone (65.59\% versus 67.74\%). No single representation performs best across all metrics.

\subsubsection*{Chunk-level versus subject-level discrepancy.}
Across both datasets, a consistent gap is observed between chunk-based and subject-disjoint performance. For example, LEAD-only reaches 99.63\% mean chunk-level accuracy on UNM but 73.81\% mean subject-level accuracy. This discrepancy underscores the importance of subject-independent evaluation in EEG-based disease classification. Chunk-based splits contain highly correlated segments from subjects seen during training and can therefore give optimistic estimates. Subject-disjoint evaluation provides a more informative assessment of performance on unseen subjects within each dataset. Taken together, the results show that hybridization can be beneficial in some settings, but does not consistently improve subject-level classification.

\subsection{Subject-Label Corruption as a Memorization Probe}

\subsubsection*{Motivation.}
The high chunk-based accuracy observed in the previous section may be partly explained by the presence of subject-specific information in EEG recordings. When chunks from the same individual appear in both the training and test sets, a model can learn to associate the characteristics of that individual's EEG with a diagnostic label. This concern has been raised in previous EEG classification studies~\cite{brookshire2024data,sugden2023generalizable,del2025transformeeg}. To investigate the role of subject-specific information in NeuroWave, we examine how the models respond when the training labels of selected subjects are deliberately changed.

If a model learns to associate individual subjects with their assigned labels, flipping a subject's training label should also affect predictions on test chunks from that subject. Under a subject-disjoint split, however, the corrupted subjects are absent from the test set. Label corruption can still affect the disease-related patterns learned during training, but the model cannot rely on having seen the test subjects before. Comparing the effect of label corruption under the two protocols therefore provides insight into the role of subject-specific information in chunk-based classification.

\subsubsection*{Protocol.}
We randomly selected approximately 10\% and 20\% of the training subjects without replacement and flipped their diagnostic labels, propagating each flipped label to all training chunks of that subject. The number of selected subjects was obtained by rounding the product of the corruption rate and the number of training subjects to the nearest integer. Selection was performed independently for each corruption rate using the corresponding experimental seed, and the selected subjects were kept identical across model configurations. Test labels, and validation labels where a validation partition was used, were left unchanged. We used the same models, hyperparameters, and splitting protocols as in the clean experiments, excluding wavelet-only models from the label-noise runs (Tables~\ref{tab:noise_unm} and~\ref{tab:noise_ds004584}). Each condition was evaluated using seeds 41, 42, and 43, and the corresponding clean runs provide the 0\% baselines.

\begin{table*}[htbp]
\centering
\caption{Label-noise sensitivity on UNM PD Rest EEG (V2), 56 subjects. Values are mean $\pm$ sample standard deviation over three seeds (41--43), in percent. Training-subject labels were corrupted at 10\% or 20\%; test labels and, where applicable, validation labels remained unchanged. Chunk-based metrics use test chunks from random chunk splits, whereas subject-disjoint metrics use held-out subjects and strict majority voting. Bold and underlining indicate the highest and second-highest distinct reported means within each column.}
\label{tab:noise_unm}
\footnotesize
\setlength{\tabcolsep}{8pt}
\renewcommand{\arraystretch}{0.92}
\textbf{(A) Chunk-based accuracy}\par\vspace{2pt}
\begin{tabular}{lccc}
\toprule
\textbf{Feature set / model} & \textbf{0\%} & \textbf{10\%} & \textbf{20\%} \\
\midrule
NeuroGPT only & 96.43 $\pm$ 0.36 & 87.55 $\pm$ 1.36 & 79.45 $\pm$ 3.03 \\
CBraMod only & 97.64 $\pm$ 0.24 & 88.19 $\pm$ 1.41 & 80.40 $\pm$ 2.72 \\
LEAD only & \textbf{99.63 $\pm$ 0.12} & \textbf{89.63 $\pm$ 0.81} & \textbf{81.02 $\pm$ 2.70} \\
Hybrid NeuroGPT + sym4 & 98.30 $\pm$ 0.10 & 88.97 $\pm$ 1.01 & 80.34 $\pm$ 2.60 \\
Hybrid CBraMod + sym4 & 97.18 $\pm$ 0.61 & 88.02 $\pm$ 1.24 & 79.89 $\pm$ 2.96 \\
Hybrid LEAD + sym4 & \underline{99.27 $\pm$ 0.16} & \underline{89.55 $\pm$ 0.93} & \underline{80.97 $\pm$ 2.75} \\
\bottomrule
\end{tabular}
\par\vspace{7pt}
\textbf{(B) Chunk-based F1}\par\vspace{2pt}
\begin{tabular}{lccc}
\toprule
\textbf{Feature set / model} & \textbf{0\%} & \textbf{10\%} & \textbf{20\%} \\
\midrule
NeuroGPT only & 97.33 $\pm$ 0.27 & 90.39 $\pm$ 1.24 & 83.95 $\pm$ 2.41 \\
CBraMod only & 98.24 $\pm$ 0.18 & 90.91 $\pm$ 1.27 & 84.66 $\pm$ 2.07 \\
LEAD only & \textbf{99.72 $\pm$ 0.09} & \textbf{92.01 $\pm$ 0.78} & \textbf{85.16 $\pm$ 2.11} \\
Hybrid NeuroGPT + sym4 & 98.73 $\pm$ 0.08 & 91.52 $\pm$ 0.96 & 84.64 $\pm$ 2.08 \\
Hybrid CBraMod + sym4 & 97.90 $\pm$ 0.47 & 90.77 $\pm$ 1.08 & 84.23 $\pm$ 2.32 \\
Hybrid LEAD + sym4 & \underline{99.45 $\pm$ 0.12} & \underline{91.95 $\pm$ 0.89} & \underline{85.12 $\pm$ 2.14} \\
\bottomrule
\end{tabular}
\par\vspace{7pt}
\textbf{(C) Subject-disjoint accuracy}\par\vspace{2pt}
\begin{tabular}{lccc}
\toprule
\textbf{Feature set / model} & \textbf{0\%} & \textbf{10\%} & \textbf{20\%} \\
\midrule
NeuroGPT only & 73.81 $\pm$ 17.98 & 64.29 $\pm$ 7.15 & 64.29 $\pm$ 14.29 \\
CBraMod only & 76.19 $\pm$ 17.98 & \underline{73.81 $\pm$ 8.25} & 66.67 $\pm$ 14.87 \\
LEAD only & 73.81 $\pm$ 8.25 & 71.43 $\pm$ 7.14 & \textbf{71.43 $\pm$ 7.15} \\
Hybrid NeuroGPT + sym4 & 73.81 $\pm$ 25.08 & 71.43 $\pm$ 7.14 & \underline{69.05 $\pm$ 4.13} \\
Hybrid CBraMod + sym4 & \underline{78.57 $\pm$ 12.37} & \textbf{76.20 $\pm$ 10.92} & 64.29 $\pm$ 12.37 \\
Hybrid LEAD + sym4 & \textbf{80.96 $\pm$ 4.13} & 69.05 $\pm$ 8.25 & 66.67 $\pm$ 4.12 \\
\bottomrule
\end{tabular}
\par\vspace{7pt}
\textbf{(D) Subject-disjoint F1}\par\vspace{2pt}
\begin{tabular}{lccc}
\toprule
\textbf{Feature set / model} & \textbf{0\%} & \textbf{10\%} & \textbf{20\%} \\
\midrule
NeuroGPT only & 76.95 $\pm$ 15.51 & 73.83 $\pm$ 3.90 & 67.45 $\pm$ 14.53 \\
CBraMod only & 80.00 $\pm$ 13.33 & \underline{78.44 $\pm$ 6.80} & 66.67 $\pm$ 13.33 \\
LEAD only & 76.87 $\pm$ 3.16 & 74.01 $\pm$ 5.21 & \textbf{73.79 $\pm$ 6.18} \\
Hybrid NeuroGPT + sym4 & 76.11 $\pm$ 23.35 & 74.17 $\pm$ 3.25 & \underline{72.36 $\pm$ 9.38} \\
Hybrid CBraMod + sym4 & \underline{80.50 $\pm$ 10.70} & \textbf{79.56 $\pm$ 7.95} & 67.31 $\pm$ 8.33 \\
Hybrid LEAD + sym4 & \textbf{83.29 $\pm$ 3.84} & 72.42 $\pm$ 6.85 & 66.54 $\pm$ 4.95 \\
\bottomrule
\end{tabular}
\end{table*}

\begin{table*}[htbp]
\centering
\caption{Label-noise sensitivity on OpenNeuro ds004584 (Rest Eyes Open), 149 subjects. Values are mean $\pm$ sample standard deviation over three seeds (41--43), in percent. Training-subject labels were corrupted at 10\% or 20\%; test labels and, where applicable, validation labels remained unchanged. Chunk-based metrics use test chunks from random chunk splits, whereas subject-disjoint metrics use held-out subjects and strict majority voting. Bold and underlining indicate the highest and second-highest distinct reported means within each column.}
\label{tab:noise_ds004584}
\footnotesize
\setlength{\tabcolsep}{8pt}
\renewcommand{\arraystretch}{0.92}
\textbf{(A) Chunk-based accuracy}\par\vspace{2pt}
\begin{tabular}{lccc}
\toprule
\textbf{Feature set / model} & \textbf{0\%} & \textbf{10\%} & \textbf{20\%} \\
\midrule
NeuroGPT only & 88.08 $\pm$ 0.23 & 81.10 $\pm$ 1.39 & 73.34 $\pm$ 1.04 \\
CBraMod only & 89.74 $\pm$ 0.90 & 80.23 $\pm$ 1.02 & 72.05 $\pm$ 1.92 \\
LEAD only & \textbf{99.22 $\pm$ 0.08} & \underline{87.86 $\pm$ 0.86} & \underline{77.31 $\pm$ 1.14} \\
Hybrid NeuroGPT + sym4 & 94.55 $\pm$ 0.37 & 84.78 $\pm$ 0.38 & 75.56 $\pm$ 0.63 \\
Hybrid CBraMod + sym4 & 90.23 $\pm$ 1.64 & 81.59 $\pm$ 0.23 & 73.37 $\pm$ 1.26 \\
Hybrid LEAD + sym4 & \underline{98.05 $\pm$ 0.32} & \textbf{88.02 $\pm$ 0.85} & \textbf{77.39 $\pm$ 0.95} \\
\bottomrule
\end{tabular}
\par\vspace{7pt}
\textbf{(B) Chunk-based F1}\par\vspace{2pt}
\begin{tabular}{lccc}
\toprule
\textbf{Feature set / model} & \textbf{0\%} & \textbf{10\%} & \textbf{20\%} \\
\midrule
NeuroGPT only & 90.95 $\pm$ 0.22 & 85.22 $\pm$ 1.16 & 78.47 $\pm$ 0.68 \\
CBraMod only & 92.25 $\pm$ 0.73 & 84.50 $\pm$ 0.54 & 77.36 $\pm$ 1.90 \\
LEAD only & \textbf{99.41 $\pm$ 0.07} & \underline{90.40 $\pm$ 0.69} & \underline{81.55 $\pm$ 1.14} \\
Hybrid NeuroGPT + sym4 & 95.87 $\pm$ 0.31 & 88.03 $\pm$ 0.25 & 80.16 $\pm$ 0.79 \\
Hybrid CBraMod + sym4 & 92.57 $\pm$ 1.28 & 85.57 $\pm$ 0.62 & 78.52 $\pm$ 1.18 \\
Hybrid LEAD + sym4 & \underline{98.51 $\pm$ 0.25} & \textbf{90.54 $\pm$ 0.68} & \textbf{81.61 $\pm$ 1.01} \\
\bottomrule
\end{tabular}
\par\vspace{7pt}
\textbf{(C) Subject-disjoint accuracy}\par\vspace{2pt}
\begin{tabular}{lccc}
\toprule
\textbf{Feature set / model} & \textbf{0\%} & \textbf{10\%} & \textbf{20\%} \\
\midrule
NeuroGPT only & 62.37 $\pm$ 8.12 & 61.29 $\pm$ 3.23 & 55.92 $\pm$ 4.93 \\
CBraMod only & 62.37 $\pm$ 11.33 & 61.30 $\pm$ 0.00 & 61.29 $\pm$ 6.45 \\
LEAD only & \underline{67.74 $\pm$ 6.45} & \textbf{66.67 $\pm$ 3.73} & \textbf{65.59 $\pm$ 9.86} \\
Hybrid NeuroGPT + sym4 & \textbf{68.82 $\pm$ 1.87} & 64.52 $\pm$ 3.23 & \underline{63.44 $\pm$ 1.86} \\
Hybrid CBraMod + sym4 & 66.67 $\pm$ 1.87 & \underline{65.59 $\pm$ 4.93} & 56.99 $\pm$ 6.72 \\
Hybrid LEAD + sym4 & 65.59 $\pm$ 3.72 & \underline{65.59 $\pm$ 9.86} & 60.22 $\pm$ 3.73 \\
\bottomrule
\end{tabular}
\par\vspace{7pt}
\textbf{(D) Subject-disjoint F1}\par\vspace{2pt}
\begin{tabular}{lccc}
\toprule
\textbf{Feature set / model} & \textbf{0\%} & \textbf{10\%} & \textbf{20\%} \\
\midrule
NeuroGPT only & 71.53 $\pm$ 8.42 & 70.40 $\pm$ 3.26 & 69.16 $\pm$ 3.17 \\
CBraMod only & 71.50 $\pm$ 3.46 & 71.17 $\pm$ 7.52 & 70.03 $\pm$ 4.39 \\
LEAD only & 75.06 $\pm$ 3.17 & \textbf{74.32 $\pm$ 8.52} & \textbf{73.04 $\pm$ 9.06} \\
Hybrid NeuroGPT + sym4 & \textbf{76.96 $\pm$ 3.38} & 72.72 $\pm$ 3.45 & \underline{72.18 $\pm$ 3.31} \\
Hybrid CBraMod + sym4 & \underline{75.76 $\pm$ 2.98} & \underline{74.19 $\pm$ 3.37} & 66.57 $\pm$ 5.97 \\
Hybrid LEAD + sym4 & 70.75 $\pm$ 4.17 & 72.75 $\pm$ 10.36 & 70.72 $\pm$ 4.20 \\
\bottomrule
\end{tabular}
\end{table*}

\subsubsection*{Chunk-level results.}
Across both datasets, chunk-based accuracy decreases as the proportion of subjects with corrupted training labels increases. Averaged across the six model configurations, accuracy drops by 9.42 and 17.73 percentage points on UNM at 10\% and 20\% label corruption, respectively. On ds004584, the corresponding drops are 9.38 and 18.48 percentage points. The F1 scores follow a similar trend across both datasets.

The magnitude of the accuracy drop is close to the proportion of subjects whose training labels were flipped. This pattern is consistent across the three foundation models and their hybrid configurations. It suggests that when a model has access to training chunks from a subject, the label assigned to that subject during training strongly influences predictions on other chunks from the same individual.

\subsubsection*{Subject-level results.}
Under subject-disjoint evaluation, the decrease in accuracy is smaller and varies more across models. On UNM, the average accuracy drops by 5.16 and 9.13 percentage points at 10\% and 20\% label corruption, respectively. On ds004584, the corresponding drops are 1.43 and 5.02 percentage points. At 20\% corruption, every evaluated model on both datasets exhibits a smaller accuracy drop under subject-disjoint evaluation than under chunk-based evaluation. The average decrease in F1 score is also smaller under subject-disjoint evaluation on both datasets.

The difference is particularly clear on ds004584. At 20\% corruption, LEAD-only accuracy decreases from 99.22\% to 77.31\% under chunk-based evaluation, whereas its subject-disjoint accuracy changes from 67.74\% to 65.59\%. Since the subjects with corrupted labels are not present in the subject-disjoint test set, their incorrect labels cannot directly affect predictions through memorization of those individuals.

\subsubsection*{Interpretation.}
Taken together, these results suggest that subject-specific information contributes to the high accuracy obtained under chunk-based evaluation. When the same subjects appear in both the training and test sets, changing their training labels leads to an accuracy drop that closely follows the corruption rate. When test subjects are held out entirely, the effect is smaller. Although the two protocols differ in baseline accuracy, training partitions, and the level at which predictions are evaluated, the consistency of this pattern across both datasets and all three foundation models supports the interpretation that subject overlap contributes to the observed performance gap. These findings reinforce the importance of evaluating EEG-based PD classification on previously unseen subjects, where performance depends on the ability of the model to generalize beyond individual EEG characteristics.

\subsection{Comparison with Prior Work}

Tables~\ref{tab:unm_accuracy_comparison} and~\ref{tab:iowa_literature} place our results alongside selected published studies on the same two datasets. For each dataset and evaluation protocol, we report the hybrid configuration with the highest mean accuracy and the best-performing baseline when it achieves higher accuracy. The comparison is intended as context rather than evidence of the superiority of one method over another, for three reasons. First, studies differ in cohort selection and recording conditions. Second, preprocessing, feature extraction, and classifiers differ. Third, and most importantly, the evaluation protocols differ. Random chunk-based evaluation, in which epochs from the same subject may appear in both training and test sets, can reward subject-specific patterns and inflate accuracy~\cite{brookshire2024data}. We therefore group results by splitting protocol. Scores based on individual chunks under subject-independent evaluation are identified separately, since they do not measure subject-level diagnostic accuracy. The numerical rankings apply only to the listed results.

\subsubsection*{UNM dataset.}
On UNM (Table~\ref{tab:unm_accuracy_comparison}), LEAD-only achieves our highest mean chunk-based accuracy (99.63\%), while hybrid LEAD with wavelet achieves our highest mean subject-disjoint accuracy (80.96\%). The latter is close to the 80.40\% leave-one-subject-out accuracy reported by Sugden and Diamandis~\cite{sugden2023generalizable}, but the evaluation protocols differ. Our result is averaged over three splits with 14 held-out subjects each, whereas leave-one-subject-out evaluation includes every subject as a test case. These differences should be considered when interpreting the reported accuracies.

\subsubsection*{University of Iowa dataset.}
On OpenNeuro ds004584 (Table~\ref{tab:iowa_literature}), LEAD-only achieves our highest mean chunk-based accuracy (99.22\%), while hybrid NeuroGPT with wavelet achieves our highest mean subject-disjoint accuracy (68.82\%). Aggul~\cite{aggul} reports a decrease in window-level accuracy for random forest from 94.57\% to 68.02\% when subject independence is enforced. The subject-level results from Aggul and Chen et al.~\cite{aggul,gumbel} provide additional context for our findings, although differences in cross-validation and prediction aggregation limit direct comparisons.

\subsubsection*{External validation.}
Sugden and Diamandis trained on UNM with leave-one-subject-out evaluation and tested on an independent Iowa cohort distinct from ds004584, reporting subject-level accuracies of 80.4\% and 82.8\%, respectively~\cite{sugden2023generalizable}. This distinction between internal subject-independent evaluation and external validation is important. Our experiments are internal: models are trained and tested within each dataset, and we do not train on one dataset and test on another. Our results therefore do not show generalization across recording sites, and cross-dataset validation remains future work.

\begin{table*}[htbp]
\centering
\caption{Comparison of PD detection results on the UNM resting-state EEG dataset. Our results are reported as mean $\pm$ sample standard deviation over seeds 41--43. Published studies differ in preprocessing and evaluation protocols. Bold and underlining indicate the highest and second-highest distinct means among the listed results within each evaluation category, excluding LEAPD (*). N/A denotes unavailable or non-equivalent metrics.}
\label{tab:unm_accuracy_comparison}
\resizebox{\textwidth}{!}{%
\begin{tabular}{lcccc}
\toprule
\textbf{Study / model} & \textbf{Accuracy (\%)} & \textbf{Precision (\%)} & \textbf{Recall (\%)} & \textbf{F1 (\%)} \\
\midrule
\multicolumn{5}{l}{\textbf{Chunk-based evaluation}} \\
\midrule
\textbf{NeuroWave (LEAD + sym4)} & 99.27 $\pm$ 0.16 & \underline{99.44 $\pm$ 0.13} & \underline{99.47 $\pm$ 0.22} & \underline{99.45 $\pm$ 0.12} \\
\textbf{LEAD only (ours)} & \textbf{99.63 $\pm$ 0.12} & \textbf{99.72 $\pm$ 0.22} & \textbf{99.72 $\pm$ 0.05} & \textbf{99.72 $\pm$ 0.09} \\
Aljalal et al. (2022), CSP~\cite{aljalalCSP} & 99.01 $\pm$ 0.93 & N/A & N/A & N/A \\
Aljalal et al. (2022), DWT~\cite{aljalal2022detection} & \underline{99.51 $\pm$ 0.64} & N/A & N/A & N/A \\
Rizvi et al. (2023), UEN-PDNet~\cite{rizvi} & 93.10 & 93.18 & 93.09 & 93.13 \\
\midrule
\multicolumn{5}{l}{\textbf{Subject-independent evaluation}} \\
\midrule
\textbf{NeuroWave (LEAD + sym4)} & \textbf{80.96 $\pm$ 4.13} & \textbf{74.26 $\pm$ 3.95} & \textbf{95.24 $\pm$ 8.25} & \textbf{83.29 $\pm$ 3.84} \\
Sugden and Diamandis (2023)~\cite{sugden2023generalizable} & \underline{80.40} & N/A & N/A & N/A \\
Sugden and Diamandis (2023)\textsuperscript{$\dagger$}~\cite{sugden2023generalizable} & 72.70 & N/A & N/A & N/A \\
Anjum et al. (2020), LEAPD\textsuperscript{*}~\cite{anjum} & 85.20 & 82.80 & 88.90 & N/A \\
\bottomrule
\end{tabular}%
}
\parbox{\textwidth}{\footnotesize\vspace{3pt}
\textbf{Protocol note:} Rizvi et al. classify single-channel EEG images. $\dagger$ denotes epoch-level scores under subject-independent splitting. The asterisk (*) indicates subject-level data leakage in LEAPD due to non-nested feature selection. Only the result marked with an asterisk (*) is excluded from the rankings.
}
\end{table*}

\begin{table*}[htbp]
\centering
\caption{Comparison of PD detection results on OpenNeuro ds004584 (resting-state, eyes open). Our results are reported as mean $\pm$ sample standard deviation over seeds 41--43. Published studies differ in preprocessing and evaluation protocols. Bold and underlining indicate the highest and second-highest distinct means among the listed results within each evaluation category. N/A denotes unavailable or non-equivalent metrics.}
\label{tab:iowa_literature}
\resizebox{\textwidth}{!}{%
\begin{tabular}{lcccc}
\toprule
\textbf{Study / model} & \textbf{Accuracy (\%)} & \textbf{Precision (\%)} & \textbf{Recall (\%)} & \textbf{F1 (\%)} \\
\midrule
\multicolumn{5}{l}{\textbf{Chunk-based evaluation}} \\
\midrule
\textbf{NeuroWave (LEAD + sym4)} & \underline{98.05 $\pm$ 0.32} & \underline{98.63 $\pm$ 0.05} & \underline{98.39 $\pm$ 0.44} & \underline{98.51 $\pm$ 0.25} \\
\textbf{LEAD only (ours)} & \textbf{99.22 $\pm$ 0.08} & \textbf{99.58 $\pm$ 0.08} & \textbf{99.23 $\pm$ 0.05} & \textbf{99.41 $\pm$ 0.07} \\
Aggul (2026), random forest~\cite{aggul} & 94.57 $\pm$ 0.34 & N/A & N/A & N/A \\
\midrule
\multicolumn{5}{l}{\textbf{Subject-independent evaluation}} \\
\midrule
\textbf{NeuroWave (NeuroGPT + sym4)} & \textbf{68.82 $\pm$ 1.87} & \textbf{73.46 $\pm$ 2.68} & \textbf{81.67 $\pm$ 11.55} & \textbf{76.96 $\pm$ 3.38} \\
Aggul (2026), random forest\textsuperscript{$\dagger$}~\cite{aggul} & \underline{68.02 $\pm$ 3.18} & N/A & N/A & N/A \\
Aggul (2026), CNN-LSTM~\cite{aggul} & 64.51 $\pm$ 6.98 & N/A & N/A & 72.09 $\pm$ 9.45 \\
Aggul (2026), ATCNN-SA~\cite{aggul} & 66.56 $\pm$ 10.19 & N/A & N/A & 74.03 $\pm$ 12.01 \\
Chen et al. (2026), Learned4~\cite{gumbel} & 66.11\textsuperscript{$\ddagger$} & N/A & 66.39 $\pm$ 9.01 & 72.32 $\pm$ 3.30 \\
Chen et al. (2026), Full8~\cite{gumbel} & 67.78\textsuperscript{$\ddagger$} & N/A & \underline{69.28 $\pm$ 3.82} & \underline{74.31 $\pm$ 1.66} \\
\bottomrule
\end{tabular}%
}
\parbox{\textwidth}{\footnotesize\vspace{3pt}
\textbf{Protocol note:} $\dagger$ denotes window-level scores under subject-independent splitting. $\ddagger$ denotes mean accuracy calculated from the published sensitivity, specificity, and class counts; the standard deviation is not included.
}
\end{table*}

\section{Conclusion}\label{sec:conclusion}

In this work, we presented \textit{NeuroWave}, a hybrid EEG-based framework for PD detection that integrates pretrained EEG foundation model embeddings with wavelet-based time--frequency features. By combining data-driven spatiotemporal representations with interpretable spectral descriptors, the proposed approach aims to balance representational richness and physiological relevance in resting-state EEG analysis.

Extensive experiments on two independent PD EEG datasets, evaluated under both chunk-based and patient-based protocols, highlight several important observations. First, wavelet-based features provide strong chunk-level baselines, but their subject-independent performance varies across datasets. Second, pretrained EEG foundation models, when used in a frozen feature-extraction setting, exhibit variable generalization behavior across datasets, which may reflect differences in acquisition conditions, population characteristics, and pretraining objectives. Third, combining wavelet features with learned embeddings improves performance in some settings, but does not consistently improve subject-level classification.

A key contribution of this study is the explicit emphasis on subject-level evaluation. Differences between chunk-level and patient-level performance underscore the risk of overestimating model capability when subject independence is not enforced. Our results reinforce the necessity of patient-based validation as a prerequisite for assessing the clinical utility of EEG-based diagnostic models.

While the proposed framework achieves high chunk-based accuracy across both datasets, several limitations remain. Small held-out cohorts limit the reliability of subject-level performance estimates. These experiments classify already diagnosed cases and do not validate early or prodromal detection. The reliance on frozen foundation models restricts task-specific adaptation, and sensitivity to electrode montage compatibility may affect transferability across datasets with substantially different channel configurations. Addressing these challenges through task-aware fine-tuning, more flexible spatial encoding, or advanced feature fusion strategies represents a promising direction for future work.

Overall, this study demonstrates the potential of combining interpretable signal-processing features with pretrained EEG representations for PD detection. The modular design of NeuroWave allows different foundation models and feature extraction methods to be incorporated into the same framework, providing a basis for future studies on other neurological disorders.

\section*{Author Contributions}
S.H., Y.T., O.S., and F.S. contributed to the conceptualization
and methodology of the study. S.H., Y.T., and O.S. developed
the software and prepared the datasets. S.H. and Y.T.
conducted and validated the experiments. S.H., Y.T., and F.S.
analyzed the results and contributed to visualization.
S.H. and Y.T. prepared the original manuscript, and S.H.
and F.S. reviewed and edited it. S.H. managed the project.
F.S. supervised the research, provided resources, and
secured funding. All authors have read and approved
the manuscript.

\section*{Data Availability Statement}
The experiments reported in this study use two publicly available EEG datasets. The University of Iowa resting-state EEG dataset is available on OpenNeuro under accession number ds004584 (\url{https://doi.org/10.18112/openneuro.ds004584.v1.0.0})~\cite{openneuro_ds004584}. The University of New Mexico resting-state EEG dataset~\cite{cavanagh2018diminished} is available from the Patient Repository for EEG Data + Computational Tools (PRED+CT)~\cite{cavanagh2017predct} at \url{http://predict.cs.unm.edu/}.

\section*{Code Availability}
The code used for EEG preprocessing, feature extraction, training, and evaluation is available to editors and reviewers upon request during peer review. A versioned public release will be deposited in a permanent repository upon publication.

\section*{Additional Information}
\textbf{Competing interests:} The authors declare no competing interests.

\section*{Funding}
This research was funded by the Iran National Science Foundation (INSF), grant number 4035911.

\bibliography{sn-bibliography}%

\end{document}